\documentclass{article}
\usepackage{spconf,amsmath,graphicx,hyperref}
\usepackage{color}

\usepackage[table]{xcolor}
\definecolor{purple2}{HTML}{EEE6FD}

\usepackage{url}
\usepackage{cite}
\usepackage{amsmath,amssymb,amsfonts}
\usepackage{graphicx}
\usepackage{textcomp}
\usepackage{caption}
\usepackage{float} 
\usepackage{graphbox}
\usepackage{tcolorbox}
\usepackage[export]{adjustbox}
\usepackage{subcaption}
\usepackage{subfiles}
\usepackage{bibentry}
\usepackage{bm}
\usepackage{multirow} 
\usepackage{makecell}
\usepackage{threeparttable}
\usepackage{pifont}
\usepackage{stfloats}
\usepackage{booktabs}
\usepackage{algpseudocode}
\usepackage[table]{xcolor}
\usepackage{wrapfig}
\allowdisplaybreaks[4]
\usepackage{flushend}

\title{
\vspace{-0.4in}
Collaborative Embodied Question Answering via\\Scene-Graph Augmented Memory Probing
\vspace{-0.1in}
}
\name{\shortstack{Jiahui He\textsuperscript{1,2,3}, Yujie Wan\textsuperscript{1,2,3}, Guoliang Li\textsuperscript{4}, Shuai Wang\textsuperscript{3}, Kejiang Ye\textsuperscript{3},\\Chengzhong Xu\textsuperscript{4}, {Fellow, IEEE}, Huseyin Arslan\textsuperscript{5}, {Fellow, IEEE}
\vspace{-0.1in}
}
\thanks{Corresponding author: Shuai Wang (s.wang@siat.ac.cn).}}
\address{\textsuperscript{1} Southern University of Science and Technology \textsuperscript{2} Shenzhen University of Advanced Technology\\\textsuperscript{3}Shenzhen Institutes of Advanced Technology \textsuperscript{4} University of Macau 
\textsuperscript{5} Istanbul Medipol University
\vspace{-0.2in}
}

\begin{document}

\maketitle

\begin{abstract}
Embodied question answering (EQA) suffers from limited onboard reasoning capacity, leading to degraded answer accuracy.
Collaborative EQA (CoEQA) is a promising solution, where a robot uses a local small vision-language model (VLM) for low-cost semantic memory and selectively invokes a remote large VLM for high-quality memory refinement. 
However, deciding which memory chunks to refine is nontrivial due to the coupling between task utility and communication resources. To this end, we propose scene-graph augmented memory probing (SGAMP), which estimates chunk-wise refinement values using scene-graph generated exams, and optimizes chunk selection under communication constraints. Despite the resulting mixed discrete--continuous nonconvexity, we develop a group relative policy optimization (GRPO) algorithm for tackling the optimization problem. 
Experiments demonstrate that SGAMP-guided GRPO improves EQA accuracy over existing benchmarks while maintaining real-time inference.
\end{abstract}
\vspace{-0.05in}

\vspace{-0.15in}
\section{INTRODUCTION}
\vspace{-0.1in}

Embodied question answering (EQA) enables users to query robots
about their past observations and experiences
\cite{sermanet2024robovqa,anwar2025remembr}.
Modern EQA systems increasingly rely on vision--language models
(VLMs) for visual understanding and long-horizon memory
construction. However, deploying strong VLMs on resource-constrained
robots incurs substantial computation cost, while continuously
offloading visual observations to an edge server introduces excessive
communication overhead. To address the issue, a promising solution
is collaborative EQA (CoEQA) \cite{li2026memory,li2026memory2,li2025embodied}, where a robot constructs low-cost semantic memory using a local small VLM and selectively
invokes a remote large VLM for memory refinement.

The obstacle to realizing CoEQA is determining which memory
chunks should be refined.
First, refinement is beneficial only for task-relevant pain
points, i.e., memory chunks containing missing or ambiguous
semantics that affect downstream EQA. Existing edge computing
schemes mainly optimize sensing, computation, or communication
efficiency \cite{wen2023task,Pan2023joint,
Zhao2024Adaptive}. While recent semantic communication evaluates
data importance through semantic similarity
\cite{liu2025goal,liu2025intelligent}, it may
miss fine-grained memory defects critical to EQA. Second, refining
a chunk requires additional visual transmission, whose feasibility
depends jointly on payload, channel condition, transmission
time, and energy. Refinement decisions and communication
resources are inherently coupled.

\begin{figure}[t]
    \centering
    \includegraphics[width=\columnwidth]{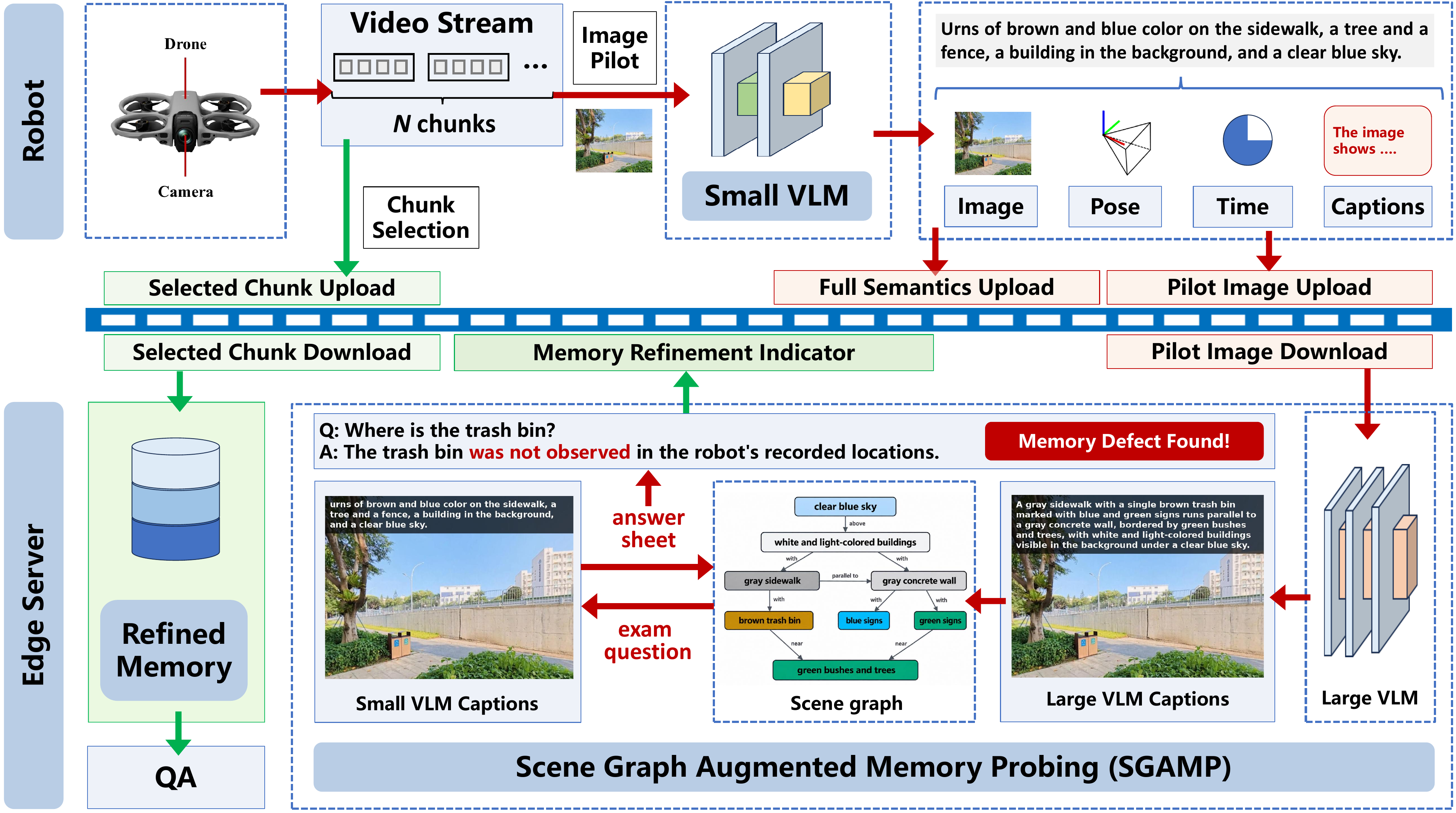}
    \vspace{-0.25in}
    \caption{The CoEQA system with our proposed SGAMP.}
    \label{fig:fig1}
    \vspace{-0.2in}
\end{figure}

To fill this gap, we propose scene-graph augmented memory
probing (SGAMP) for CoEQA, as shown in Fig.~\ref{fig:fig1}. SGAMP constructs scene graphs from a small pilot subset and leverages
forward simulation to generate question-answer pairs for probing memory defects.
In contrast to existing non-SG methods \cite{liu2025intelligent,li2026memory,li2026memory2}, SGAMP enables scene-centric probes to expose object- and relation-level defects in onboard memory \cite{gu2024conceptgraphs,uehara2023k}. 
The resulting probe errors provide chunk-wise refinement values, which are integrated with
communication constraints to jointly optimize chunk selection,
transmission time, and energy allocation. To tackle the resulting
mixed discrete--continuous problem, we develop a group relative policy optimization (GRPO) algorithm.
Finally, experiments demonstrate that our SGAMP more effectively identifies task-relevant memory defects, 
achieving average accuracy gains of 10.30 and 2.26 percentage points compared to semantic communication \cite{liu2025intelligent} and memory optimization \cite{li2026memory,li2026memory2}, respectively. The proposed GRPO accelerates the convergence speed compared to vallina DQN and achieves 10x computation time acceleration compared to optimization methods.

\vspace{-0.15in}
\section{System Model}
\label{sec:system}
\vspace{-0.1in}

We consider a collaborative embodied
question answering (CoEQA) system consisting of an embodied
robot and an edge server. The robot continuously
captures visual observations, and its trajectory is partitioned into
$N$ temporal chunks, indexed by $\mathcal{N}=\{1,\ldots,N\}$.
For chunk $n$, the robot records
$\mathcal{D}_n=\{(t_{i,n},\mathbf{s}_{i,n},\mathbf{v}_{i,n})\}_{i\in
\mathcal{I}_n}$, where $t_{i,n}$, $\mathbf{s}_{i,n}\in\mathbb{R}^6$,
and $\mathbf{v}_{i,n}\in\mathbb{R}^{L\times W\times C}$ denote the
timestamp, robot pose, and RGB observation, respectively.

Since transmitting semantics reduces communication overhead compared to transmitting images, the robot applies a lightweight onboard VLM $f_S(\cdot)$ to
sampled observations to upload the semantic memory
$\mathcal{M}_n^S$ \cite{anwar2025remembr}. 
For memory chunks that require refinement,
additional visual observations are uploaded and processed by a
stronger edge VLM $f_L(\cdot)$, yielding $\mathcal{M}_n^L$.
Let $x_n\in\{0,1\}$ indicate whether chunk $n$ is refined at the edge.
The refined memory is
$\mathcal{M}(\mathbf{x})
=\bigcup_{n=1}^{N}\mathcal{M}_n(x_n)$,
where each chunk is a mixture of memory
\begin{equation}
\mathcal{M}_n(x_n)=
(1-x_n)\mathcal{M}_n^S+x_n\mathcal{M}_n^L.
\end{equation}

However, edge memory refinement incurs additional communication cost. 
Let $U_n$
denote the incremental visual payload of chunk $n$, excluding data
already available at the edge. Let $\tau_n$ and $e_n$ denote the
transmission time and energy allocated to chunk $n$, respectively.
With bandwidth $B$, channel power gain $H_n$, and noise power
$\sigma^2$, the number of transmitted bits is
$C_n(e_n,\tau_n)
=
\tau_n B\log_2\!\left(
1+\frac{H_ne_n}{\sigma^2\tau_n}
\right)$.
Hence, a selected chunk must satisfy
$C_n(e_n,\tau_n)\ge x_nU_n, \forall n$.
The peak-power constraint is equivalently written as
$0\le e_n\le P_{\max}\tau_n$. Moreover, letting $\bar{T}_n$ denote
the maximum transmission duration of chunk $n$, we impose
$0\le\tau_n\le x_n\bar{T}_n$, which ensures that no communication
resource is allocated when $x_n=0$.

\vspace{-0.15in}
\section{Proposed SGAMP Method}
\label{sec:sgam}
\vspace{-0.1in}

Given a query $q$, the QA system retrieves relevant entries from
$\mathcal{M}(\mathbf{x})$ and generates an answer using an LLM
\cite{lewis2020rag} at the edge server. 
Thus, the final metric to be maximized is
\begin{equation}
\Psi[\mathcal{M}(\mathbf{x})]
=
\mathbb{E}_{q\sim P_Q}
\!\left[
S\!\left(
\texttt{LLM}(q\mid\mathcal{M}(\mathbf{x})),a^\star(q)
\right)
\right],
\end{equation}
where $P_Q$ is the query distribution, $a^\star(q)$ is the reference
answer, and $S(\cdot,\cdot)\in[0,1]$ measures answer quality. 

The goal of CoEQA is to maximize $\Psi[\mathcal{M}(\mathbf{x})]$ under communication constraints, which yields the following:
\begin{subequations}
\label{prob:system}
\begin{align}
\mathcal{P}:\quad
\max_{\mathbf{x},\boldsymbol{\tau},\mathbf{e}}\quad
& \Psi[\mathcal{M}(\mathbf{x})] \\
\mathrm{s.t.}\quad
& C_n(e_n,\tau_n)\ge x_nU_n,\quad \forall n,\\
& 0\le e_n\le P_{\max}\tau_n,\quad \forall n,\\
& 0\le\tau_n\le x_n\bar{T}_n,\quad \forall n,\\
& \sum_{n=1}^{N}\tau_n\le T_{\rm ref},\
  \sum_{n=1}^{N}e_n\le E_{\rm ref},\\
& x_n\in\{0,1\},\quad \forall n,
\end{align}
\end{subequations}
where $T_{\rm ref}$ and $E_{\rm ref}$ denote the time and energy budgets.

Problem~$\mathcal{P}$ jointly determines which memory chunks
should be refined and how the limited transmission time and energy
should be allocated. 
Challenges in solving $\mathcal{P}$ are two-fold: (i) lack of an explicit form for
$\Psi[\mathcal{M}(\mathbf{x})]$; (ii) discrete refinement decisions $\mathbf{x}$.
We propose SGAMP and GRPO for tackling (i) and (ii) in Sections 3.1 and 3.2, respectively.

\vspace{-0.1in}
\subsection{Memory Probing via Scene Graphs}
\label{sec:optimization}
\vspace{-0.05in}

The ideal marginal utility of refining chunk $n$ is
$\Delta\Psi_n
=
\Psi[\mathcal{M}^{(n)}]
-
\Psi[\mathcal{M}^{S}]$. 
But directly evaluating $\Delta\Psi_n$ is unavailable before the memory refinement. 
The SGAMP therefore constructs a task-aware proxy using only a
small pilot subset.\footnote{The pilot time and energy overhead can be readily computed following the same communication model in Section 2.}
Specifically, for chunk $n$, we sample
$\Omega_n\subseteq\mathcal{I}_n$ with
$|\Omega_n|=\rho_n|\mathcal{I}_n|$, where $0<\rho_n\ll1$, and obtain
$\widetilde{\mathcal{C}}_n^{m}
=
\{c_{i,n}^{m}\}_{i\in\Omega_n},
\ m\in\{S,L\}$,
where the small-VLM captions are available from onboard memory
construction, while the large VLM processes only the pilot
observations.

We construct a lightweight scene graph from the large-VLM pilot
captions,
\begin{equation}
\widetilde{\mathcal{G}}_n^{L}
=
\texttt{SceneGraph}\!\left(
\widetilde{\mathcal{C}}_n^{L},
\{t_{i,n},\mathbf{s}_{i,n}\}_{i\in\Omega_n}
\right),
\label{eq:scene_graph}
\end{equation}
where nodes represent semantic entities and attributes, while edges
encode spatial and temporal relations with pose and timestamp
grounding \cite{gu2024conceptgraphs}, as shown at the lower part of Fig.~\ref{fig:fig1}
Based on
$\widetilde{\mathcal{G}}_n^{L}$, SGAMP generates $L_n$ scene-centric
probe exams using LLM \cite{uehara2023k}
\begin{equation}
\mathcal{Q}_n^{P}
:=
\{(q_{n,l},a_{n,l}^{L},z_{n,l})\}_{l=1}^{L_n}=\texttt{LLM}(\widetilde{\mathcal{G}}_n^{L}),
\label{eq:probe_set}
\end{equation}
where $q_{n,l}$ is the probe question, $a_{n,l}^{L}$ is its reference answer, and $z_{n,l}$ is the probe type. Each probe is answered using only the small-VLM memory:
\begin{align}
\widehat{a}_{n,l}^{S}
=
\texttt{LLM}(q_{n,l}\mid\mathcal{M}_n^{S}), \ 
e_{n,l}
=
1-S_P(\widehat{a}_{n,l}^{S},a_{n,l}^{L}),
\label{eq:probe_error}
\end{align}
where $S_P(\cdot,\cdot)\in\{0,1\}$ evaluates probe correctness.
Thus, $e_{n,l}=1$ indicates a task-relevant memory defect exposed by
probe $l$.
To account for different probe types, we assign a nonnegative weight
$\omega_z$ with 
$\sum_{l=1}^{L_n}
\omega_{z_{n,l}}=1$ to each type and define the \emph{memory refinement indicator (MRI)} as
$\textit{MRI}_n
=\sum_{l=1}^{L_n}
\omega_{z_{n,l}}e_{n,l}
$. As shown in Appendix A, a larger MRI indicates that the onboard memory contains more task-relevant defects
and is therefore expected to benefit more from edge refinement.
Accordingly, MRI is used as a tractable proxy for the
unknown marginal utility $\Delta\Psi_n$, yielding the task-aware
surrogate
$V(\mathbf{x})
=
\sum_{n=1}^{N}\textit{MRI}_n x_n$.

\vspace{-0.1in}
\subsection{GRPO Memory Refinement}
\label{sec:grpo}
\vspace{-0.05in}

Replacing the objective in $\mathcal P$ with the MRI
surrogate yields
\begin{equation}
\mathcal P_1:\quad
\max_{\mathbf x,\boldsymbol\tau,\mathbf e}V(\mathbf x)
\quad
\mathrm{s.t.}\ \text{constraints in~\eqref{prob:system}}.
\label{prob:p1}
\end{equation}
We solve $\mathcal P_1$ using GRPO
\cite{shao2024deepseekmath,zhang2025indoor}.
The state is
$\mathbf s=[\mathbf z_1^\top,\ldots,\mathbf z_N^\top,
T_{\rm ref},E_{\rm ref}]^\top$,
where $\mathbf z_n=[\textit{MRI}_n,U_n,H_n,\bar T_n]^\top$.

For subset $\mathcal S$, let
$$E^\star(\mathcal S)=
\min_{\boldsymbol\tau}\sum_{n\in\mathcal S}
(\sigma^2\tau_n/H_n)(2^{U_n/(B\tau_n)}-1)$$
under the time and peak-power constraints
in~\eqref{prob:system}.
This convex subproblem is solved via KKT conditions,
with $E^\star(\varnothing)=0$ and $+\infty$ for infeasible sets.
Given $h_t=(\mathbf s,\mathcal S_t)$, a dense network
outputs $N+1$ logits.
The policy $\pi_\theta(\cdot\mid h_t)$ applies softmax
over stop and unselected chunks satisfying
$E^\star(\mathcal S_t\cup\{n\})\le E_{\rm ref}$.
Each check jointly reallocates resources over the augmented subset.
Selection starts from $\varnothing$ and ends at stop
or when no feasible addition remains.
Training uses offline full-subset feasibility tables,
whereas inference caches KKT checks within each decision.

For each state, $\pi_{\theta_{\rm old}}$ samples $G$
trajectories with terminal rewards $r_g=V(\mathbf x_g)$
and shared trajectory advantages
\begin{equation}
\widehat A_g=
\frac{r_g-\bar r}
{\sqrt{G^{-1}\sum_{j=1}^{G}(r_j-\bar r)^2}+\delta},
\
\bar r=G^{-1}\sum_{j=1}^{G}r_j,
\label{eq:grpo_advantage}
\end{equation}
where $\delta>0$ stabilizes normalization.
With per-action ratios
$\rho_{g,t}(\theta)=
\pi_\theta(a_{g,t}\mid h_{g,t})/
\pi_{\theta_{\rm old}}(a_{g,t}\mid h_{g,t})$,
we maximize
\begin{equation*}
\begin{aligned}
J(\theta)
={}&\frac{1}{|\mathcal D|}
\sum_{(g,t)\in\mathcal D}
\min\big\{
\rho_{g,t}\widehat A_g,\\
&\quad
\operatorname{clip}(\rho_{g,t},1-\epsilon,1+\epsilon)
\widehat A_g
\big\}
+\eta\overline{\mathcal H},
\end{aligned}
\end{equation*}
where $\mathcal D$ excludes post-termination padding,
$\overline{\mathcal H}$ is the mean action entropy,
and $\epsilon$ and $\eta$ control clipping and entropy.
Inference generates $K=4$ trajectories: one greedy and three sampled with logits $\ell_\theta/8$.
As shown in Appendix B, GRPO can substantially reduce computational overhead while maintaining near-optimal
solution quality.

\vspace{-0.15in}
\section{EXPERIMENTS}
\label{sec:experiments}
\vspace{-0.1in}

\begin{table}[!t]
\centering
\caption{Onboard versus edge VLMs in Town04.}
\vspace{-0.1in}
\label{tab:vlm_tradeoff}

\footnotesize
\renewcommand{\arraystretch}{1.08}
\setlength{\tabcolsep}{4pt}

\begin{tabular*}{\columnwidth}
{@{\extracolsep{\fill}}lcccc@{}}
\hline
\textbf{VLM}
& \textbf{Model Size}
& \textbf{Upload}
& \textbf{VLM Latency}
& \textbf{EQA ACC} \\
\hline

Onboard-Small
& 1.8B
& \textbf{57.06 kB}
& \textbf{193 ms}
& 78.0\% \\

Edge-Large
& 8B
& 27.81 MB
& 1097 ms
& \textbf{93.3\%} \\
\hline
\end{tabular*}
\vspace{-0.1in}
\end{table}

\begin{table*}[t]
\centering
\caption{Benchmark evaluation results in Town04, Town05, and Town06 scenarios over 20 random runs.
\vspace{-0.05in}
}
\label{tab:resource_allocation}
\footnotesize
\renewcommand{\arraystretch}{1.08}
\setlength{\tabcolsep}{2.5pt}
\begin{tabular*}{\textwidth}{@{\extracolsep{\fill}}lcccccccccccc@{}}
\hline
\multirow{2}{*}{\textbf{Method}} & \multicolumn{4}{c}{\textbf{Town04}} & \multicolumn{4}{c}{\textbf{Town05}} & \multicolumn{4}{c}{\textbf{Town06}} \\
\cline{2-5}\cline{6-9}\cline{10-13}
& \textbf{Acc.}$\uparrow$ & \textbf{FRC}$\uparrow$ & $N_{\rm ref}\uparrow$ & \textbf{Time (s)}$\downarrow$ & \textbf{Acc.}$\uparrow$ & \textbf{FRC}$\uparrow$ & $N_{\rm ref}\uparrow$ & \textbf{Time (s)}$\downarrow$ & \textbf{Acc.}$\uparrow$ & \textbf{FRC}$\uparrow$ & $N_{\rm ref}\uparrow$ & \textbf{Time (s)}$\downarrow$ \\
\hline
REMEMBR~\cite{anwar2025remembr} & $52.50\%$ & $0.00\%$ & $0.00$ & -- & $52.50\%$ & $0.00\%$ & $0.00$ & -- & $65.00\%$ & $0.00\%$ & $0.00$ & -- \\
Fixed & $76.25\%$ & $56.09\%$ & $5.00$ & \cellcolor{purple2}\textbf{$6.85\times10^{-5}$} & $75.50\%$ & $46.91\%$ & $5.00$ & \cellcolor{purple2}\textbf{$6.99\times10^{-5}$} & $71.13\%$ & $50.83\%$ & $5.00$ & \cellcolor{purple2}\textbf{$6.90\times10^{-5}$} \\
Greedy & $79.50\%$ & $60.83\%$ & $5.55$ & $0.0084$ & $74.88\%$ & $48.38\%$ & $4.80$ & $0.0065$ & $73.50\%$ & $57.62\%$ & $6.15$ & $0.0097$ \\
SemCom~\cite{liu2025intelligent} & $78.13\%$ & $59.11\%$ & $4.70$ & $0.0063$ & $72.75\%$ & $45.88\%$ & $4.55$ & $0.0061$ & $71.75\%$ & $40.24\%$ & $5.90$ & $0.0091$ \\
ComCen~\cite{ye2025integrated} & $59.25\%$ & $17.92\%$ & $1.00$ & $0.0026$ & $57.13\%$ & $9.85\%$ & $1.00$ & $0.0026$ & $66.63\%$ & $10.83\%$ & $1.00$ & $0.0027$ \\
GAE~\cite{li2026memory} & $\underline{89.88\%}$ & \cellcolor{purple2}\textbf{$81.93\%$} & $6.95$ & $2.4467$ & $78.38\%$ & \cellcolor{purple2}\textbf{$63.53\%$} & $4.90$ & $2.7461$ & $78.50\%$ & $74.76\%$ & $6.50$ & $2.3568$ \\
SGAMP PMM~\cite{khalili2019joint} & $89.63\%$ & $80.26\%$ & $\underline{7.05}$ & $0.5100$ & \cellcolor{purple2}\textbf{$80.25\%$} & $\underline{62.43\%}$ & \cellcolor{purple2}\textbf{$5.60$} & $0.5058$ & $80.63\%$ & $81.55\%$ & $\underline{7.25}$ & $0.4307$ \\
SGAMP DQN~\cite{mnih2015human} & $85.58\%$ & $69.34\%$ & $6.25$ & $\underline{0.0022}$ & $75.67\%$ & $47.84\%$ & $4.82$ & $\underline{0.0017}$ & $\underline{82.08\%}$ & $\underline{83.97\%}$ & $7.10$ & $\underline{0.0024}$ \\
\textbf{SGAMP GRPO (Ours)} & \cellcolor{purple2}\textbf{$91.08\%$} & $\underline{80.95\%}$ & \cellcolor{purple2}\textbf{$7.12$} & $0.0311$ & $\underline{79.00\%}$ & $59.49\%$ & $\underline{5.53}$ & $0.0269$ & \cellcolor{purple2}\textbf{$83.46\%$} & \cellcolor{purple2}\textbf{$95.60\%$} & \cellcolor{purple2}\textbf{$7.57$} & $0.0329$ \\
\hline
\end{tabular*}
\vspace{-0.05in}
\end{table*}

\begin{figure}[!t]
\centering
\includegraphics[width=\columnwidth]{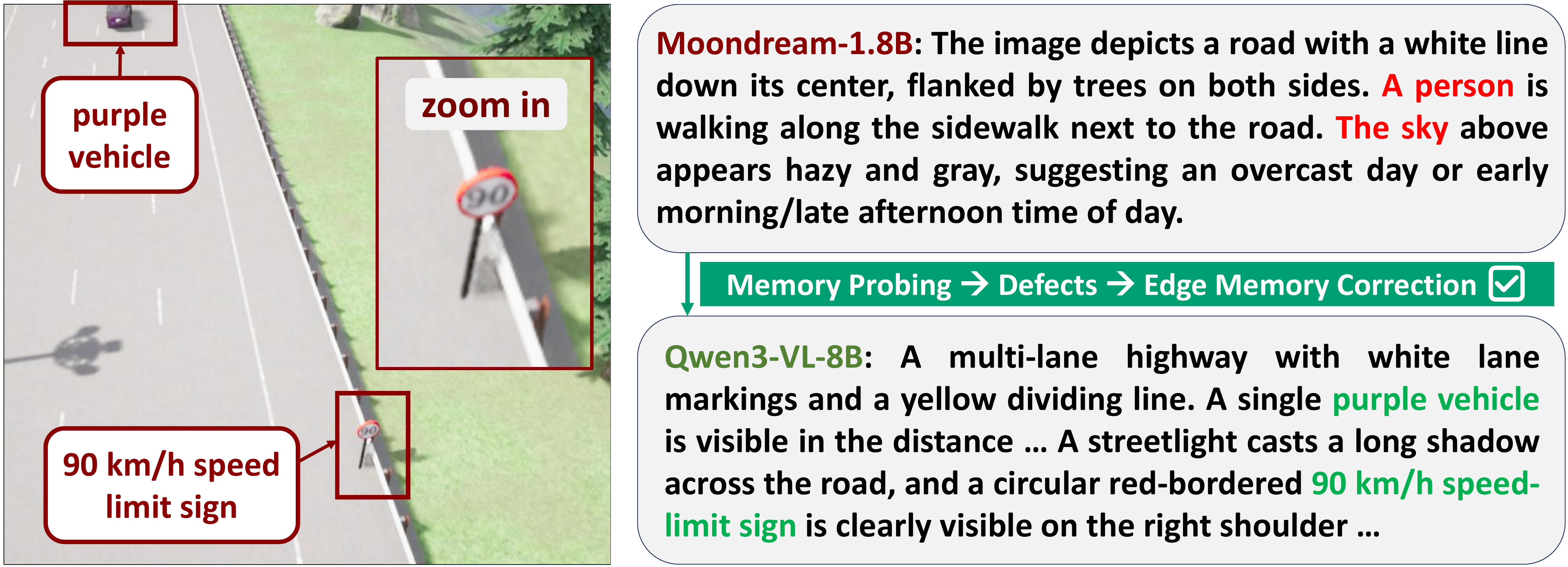}
\vspace{-0.2in}
\caption{SGAMP refinement recovers a missed traffic sign.}
\label{fig:refinement_case}
\vspace{-0.2in}
\end{figure}

\begin{figure}[t]
\centering
\includegraphics[width=\columnwidth]{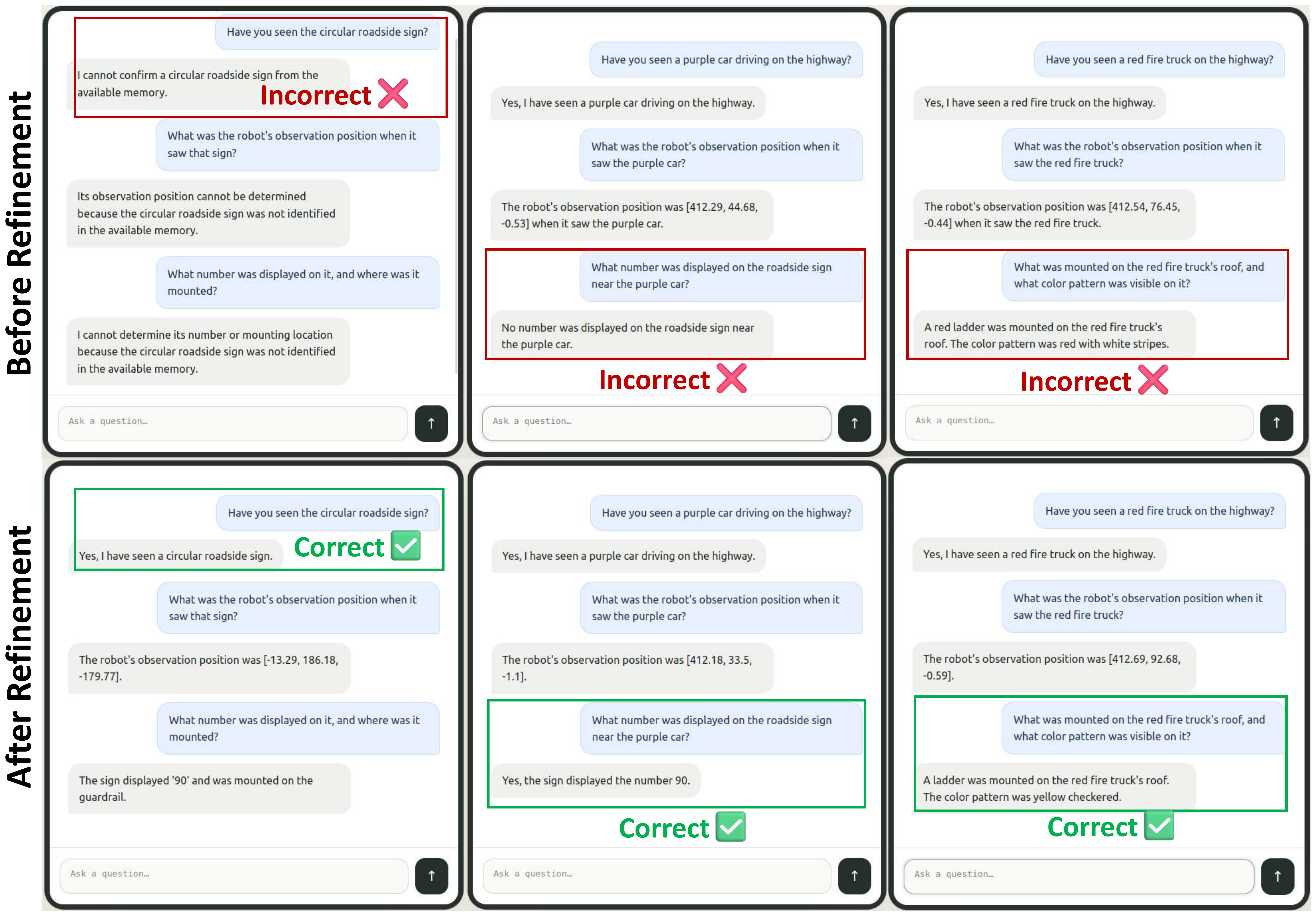}
\vspace{-0.2in}
\caption{EQA comparison before and after memory refinement.}
\label{fig:eqa_refinement}
\vspace{-2mm}
\end{figure}

\begin{figure}[!t]
\centering
\newlength{\townmapheight}
\setlength{\townmapheight}{0.27\columnwidth}
\begin{minipage}[t]{0.32\columnwidth}
    \centering
    \includegraphics[height=\townmapheight]{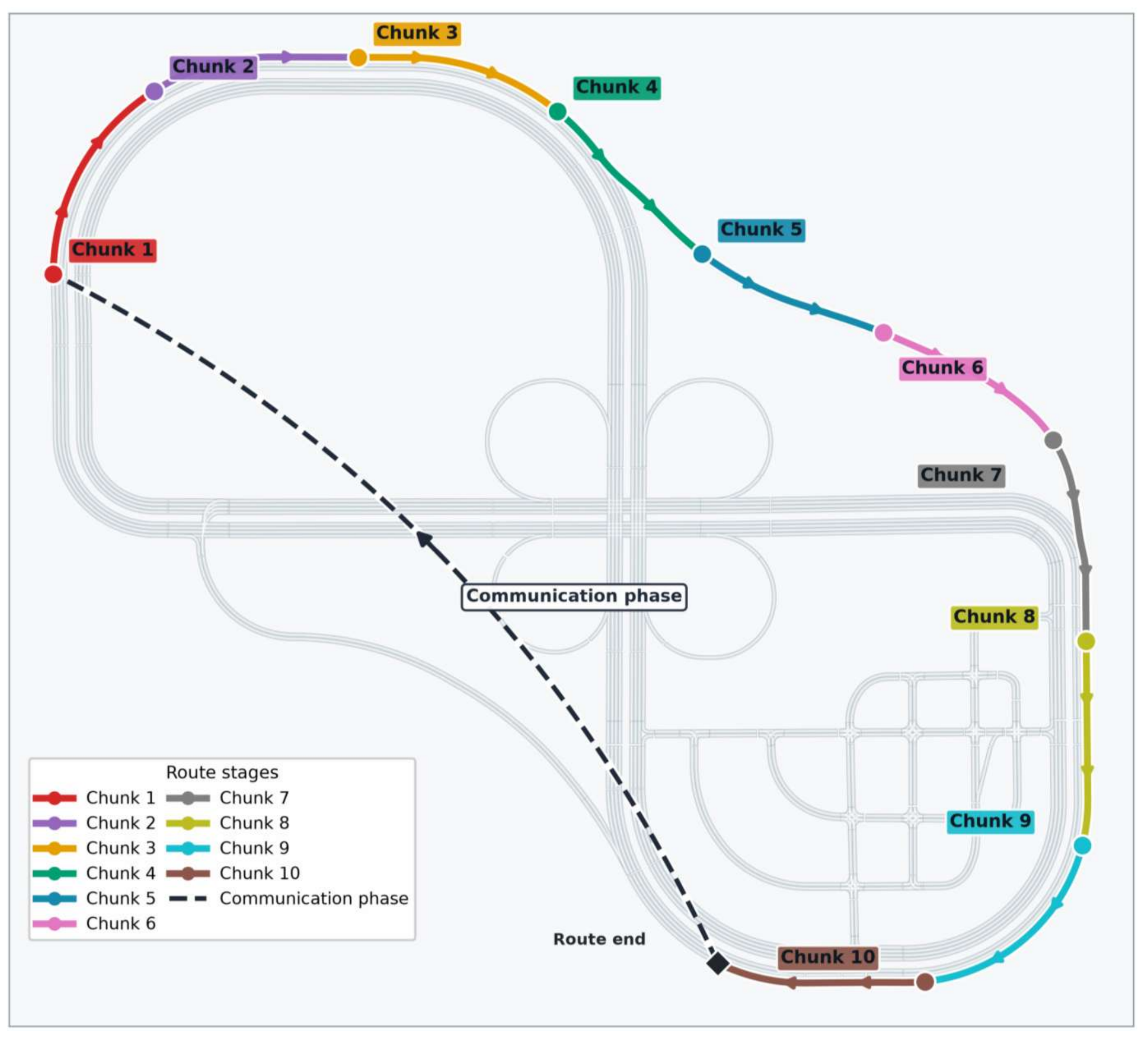}
    \par\vspace{1mm}
    \small (a) Town04
\end{minipage}
\hfill
\begin{minipage}[t]{0.32\columnwidth}
    \centering
    \includegraphics[height=\townmapheight]{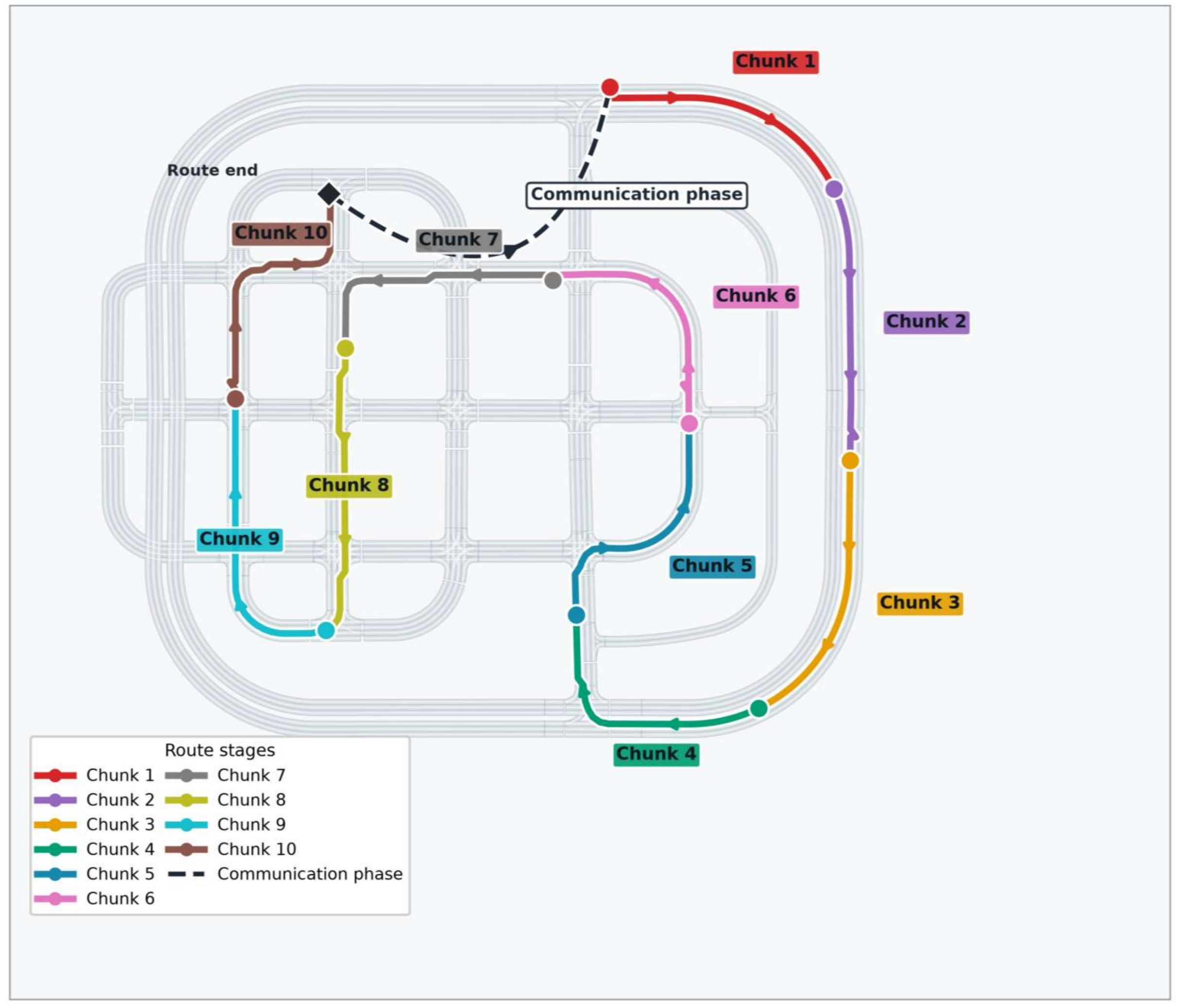}
    \par\vspace{1mm}
    \small (b) Town05
\end{minipage}
\hfill
\begin{minipage}[t]{0.32\columnwidth}
    \centering
    \includegraphics[height=\townmapheight]{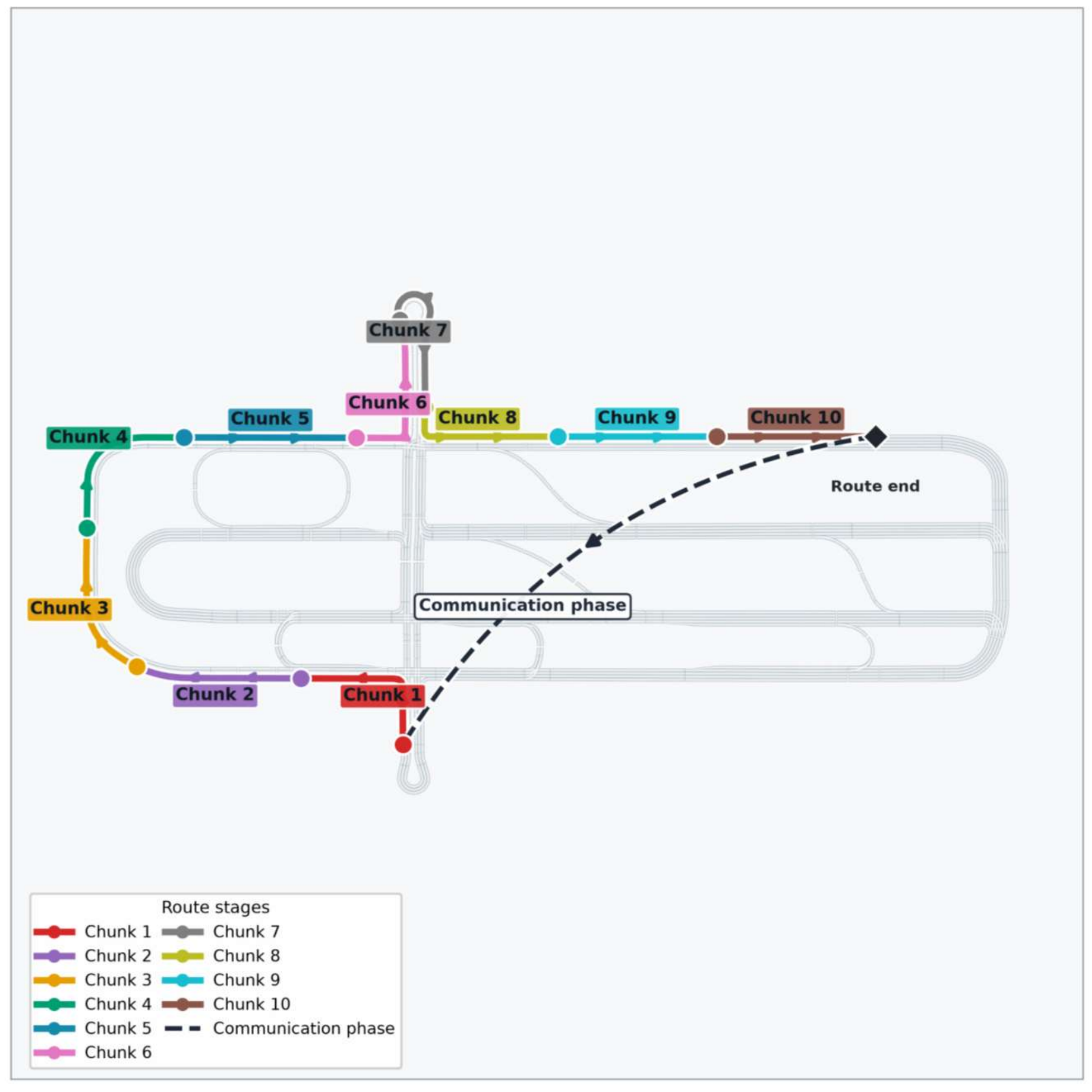}
    \par\vspace{1mm}
    \small (c) Town06
\end{minipage}
\vspace{-1mm}
\caption{CARLA settings for Table~\ref{tab:resource_allocation}.}
\label{fig:cross_town_setup}
    \vspace{-0.25in}
\end{figure}


\begin{figure}[t]
\centering
\begin{minipage}[b]{0.33\columnwidth}
    \centering
    \includegraphics[width=\linewidth]{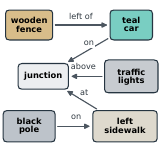}
    \par\vspace{0.5mm}
    \footnotesize (a) Pilot scene graph
\end{minipage}
\hfill
\begin{minipage}[b]{0.33\columnwidth}
    \centering
    \includegraphics[width=\linewidth]{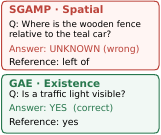}
    \par\vspace{0.5mm}
    \footnotesize (b) Probe comparison
\end{minipage}
\hfill
\begin{minipage}[b]{0.3\columnwidth}
    \centering
    \includegraphics[width=\linewidth]{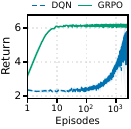}
    \par\vspace{0.5mm}
    \footnotesize (c) Training process
\end{minipage}
\vspace{-0.05in}
\caption{Illustration of pilot scene graph, probe examples from the same chunk, and the training processes in Town06.}
\label{fig:grpo_convergence}
\vspace{-0.1in}
\end{figure}

\begin{figure}[t]
\centering

\begin{minipage}[t]{0.49\columnwidth}
    \centering
    \includegraphics[width=\linewidth]{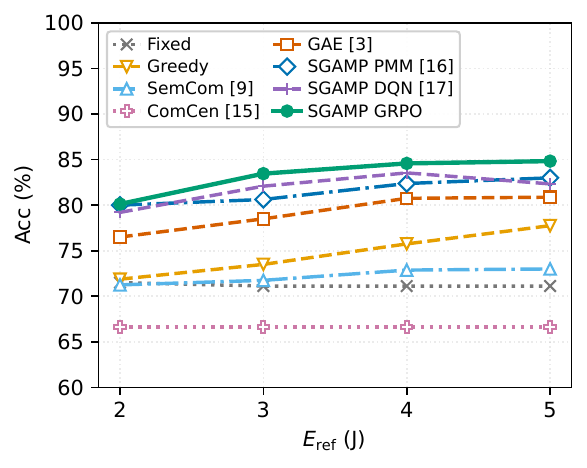}
    \vspace{-1mm}
    \small (a) EQA accuracy versus $E_{\rm ref}$
\end{minipage}
\hfill
\begin{minipage}[t]{0.49\columnwidth}
    \centering
    \includegraphics[width=\linewidth]{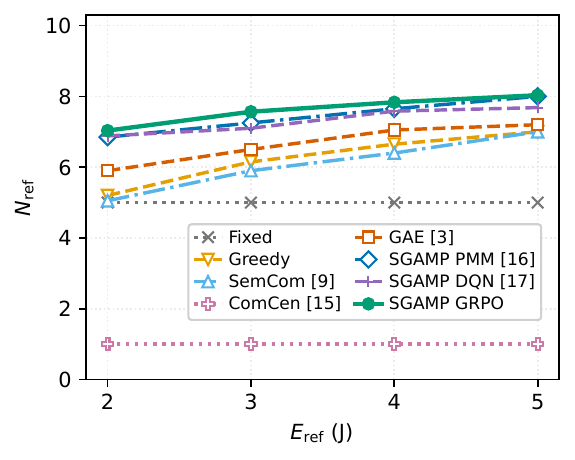}
    \vspace{-0.15in}
    \small (b) $N_{\rm ref}$ versus $E_{\rm ref}$
\end{minipage}
\vspace{-0.05in}
\caption{ACC and $N_{\rm ref}$ versus energy budget in Town06.}
\label{fig:energy_budget}
\vspace{-0.1in}
\end{figure}

We implement the proposed CoEQA system with SGAMP and GRPO in Python.
Experiments are conducted in CARLA Town04, Town05, and Town06
\cite{carla} on a Linux workstation equipped with an AMD 3.7 GHz CPU
and an NVIDIA GeForce RTX 4090 GPU. 
Town04 is a basic map, Town05 is a dense city map with additional $10$\,dB communication blockage, and Town06 is a large map with long robot-server distance.
We set the number of chunks $N=10$ for all maps.
Ten target objects are placed
along the driving routes, including five differently colored cars, a
fire truck, a motorcycle, a bus, a taxi, and a traffic cone. The
evaluation questions cover object presence and object spatial relation. Qwen3-VL-8B and Moondream-1.8B are
used as the edge and onboard VLMs, respectively
\cite{bai2025qwen3vl}. We use mxbai-embed-large-v1 for text embedding,
Milvus for memory retrieval \cite{wang2021milvus}, and Qwen3-30B for
EQA inference \cite{yang2025qwen3}.

For communication, we set $B=10$ MHz, $\sigma^2=-100$ dBm, and
$P_{\max}=100$ mW. The channel of chunk $n$ is modeled as
$\mathbf{h}_n=\sqrt{g_0\xi d_n^{-\alpha}}\mathbf{z}_n$, where $d_n$ is the robot-to-server distance computed from the chunk-$n$ trajectory in
Fig.~\ref{fig:cross_town_setup},
$\mathbf{z}_n\sim\mathcal{CN}(\mathbf{0},\mathbf{I}_M)$,
$g_0=10^{-3}$ and $\xi=10^{-2}$ correspond to $-30$ dB and
$-20$ dB, respectively, $\alpha=3$, and $M=256$. The effective
channel gain is $H_n=\|\mathbf{h}_n\|_2^2$ \cite{li2026memory2}.
Unless otherwise specified, we set the total refinement communication time budget to \(T_{\mathrm{ref}} = 75\,\mathrm{s}\) and the refinement energy budget to \(E_{\mathrm{ref}} = 3.0\,\mathrm{J}\). 
For GAE and SGAMP, each chunk has four probes, i.e., $L_n=4$.
All schemes are evaluated on 20 runs with independently generated object locations and channel realizations.
In each run, the EQA test contains 20 presence and 20 spatial relation questions.
We adopt ACC and FRC as performance metrics, where ACC is the EQA accuracy and FRC measures fine-grained recovery coverage. 
The reported ACC and FRC are averaged over the 20 realizations.

We compare SGAMP with the following benchmarks: \textbf{Remembr}~\cite{anwar2025remembr}: onboard small VLM without edge refinement; \textbf{Fixed}: allocates a fixed transmission time to each selected chunk; \textbf{Greedy}: selects chunks in descending MRI order; \textbf{SemCom}~\cite{liu2025intelligent}: ranks chunks by dissimilarity between large-VLM and small-VLM captions; \textbf{ComCen}~\cite{ye2025integrated}: maximizes the sum rate; \textbf{GAE}~\cite{li2026memory}: caption-based probing without scene graph.
 \textbf{SGAMP PMM}~\cite{khalili2019joint}: solves $\mathcal{P}_1$ using penalty majorization minimization; \textbf{SGAMP DQN}~\cite{mnih2015human}:  solves $\mathcal{P}_1$ using DQN.

First, we evaluate the effectiveness of CoEQA. 
Table~\ref{tab:vlm_tradeoff} demonstrates the communication and computation advantages of the onboard model. However, these efficiency gains come at the cost of reduced EQA accuracy, from 93.3\% to 78.0\%.
Figures~\ref{fig:refinement_case} and~\ref{fig:eqa_refinement} further illustrate how edge refinement restores missing semantic details and subsequently corrects downstream answers. 
For instance, the small VLM fails to spot a 90 km/h speed-limit sign, introducing a memory defect. Upon memory probing, the large VLM re-captions the scene and correctly retains the sign.

Next, we conduct benchmark evaluations across multiple maps. As shown in Table~\ref{tab:resource_allocation}, GRPO achieves the highest accuracy in Town04 and Town06, reaching 91.08\% and 83.46\%, respectively, while its FRC also ranks among the top. Compared with GAE, the scene graph explicitly models spatial relationships among objects, enabling more effective identification of scene-relevant memory defects. SemCom achieves moderate performance because semantic dissimilarity does not directly reflect memory quality.
ComCen concentrates resources on few chunks and therefore attains lower QA accuracy despite maximizing the communication rate. 
SGAMP-GRPO also outperforms its ablation variants SGAMP-PMM and SGAMP-DQN in Town04 and Town06, demonstrating the algorithmic advantage of the proposed GRPO with KKT-mask.
SGAMP-GRPO accelerates the computation speed by over 10x compared to PMM.

To gain insight into Table~\ref{tab:resource_allocation}, Fig.~\ref{fig:grpo_convergence}a shows that our SGAMP can profile the object nodes and the spatial relations from the pilot scenes. As such, the questions it generates are more scene-relavent than those of GAE, as shown in Fig.~\ref{fig:grpo_convergence}b, which makes the memory probing substantially finer-grained and more discriminative.
To see why GRPO outperforms DQN, 
Fig.~\ref{fig:grpo_convergence}c provides the mean return $V(\mathbf{x})$ versus the episode. 
DQN and GRPO are trained with the same dense architecture, 1,600 training contexts, 240 validation contexts, and 3 seeds.
Both methods show converging returns as episodes increase. However, GRPO learns faster and attains consistently higher returns than DQN.

Finally, to evaluate the sensitivity of our scheme to the refinement energy budget, Fig.~\ref{fig:energy_budget} presents the results in Town06 for $E_{\rm ref}\in\{2,3,4,5\}$\,J. As the refinement energy budget increases, the GRPO accuracy improves from 80.13\% to 84.83\%, while the average number of refined chunks increases from 7.03 to 8.03, demonstrating that a larger energy budget enables more extensive memory refinement and consequently improves EQA performance.

\vspace{-0.1in}
\section{CONCLUSION}
\label{sec:conclusion}
\vspace{-0.1in}

In this paper, we proposed SGAMP, an edge-collaborative framework that uses scene-graph-guided probing to identify ambiguous memory chunks for large VLM refinement under limited communication resources. We further developed a GRPO-based algorithm for joint memory selection and resource allocation. Experiments in various maps demonstrate that SGAMP-guided GRPO significantly improves EQA accuracy while achieving faster computations.

\bibliographystyle{IEEEbib}
\bibliography{ref}

\clearpage
\appendix
\renewcommand{\thesection}{APPENDIX}
\renewcommand{\thesubsection}{\Alph{subsection}}

\setlength{\textfloatsep}{6pt plus 1pt minus 1pt}
\setlength{\floatsep}{6pt plus 1pt minus 1pt}
\setlength{\intextsep}{6pt plus 1pt minus 1pt}

\section{Supplementary Materials}
\label{app:analysis}

\subsection{Validation of the Memory Refinement Indicator}
\label{app:mri}

This section investigates the relationship between MRI and the actual EQA accuracy gain from memory refinement.
Specifically, we evaluate the accuracy gain obtained by refining a single chunk $n$ individually, while retaining the memories of all other chunks.
This gain corresponds to the marginal utility $\Delta\Psi_n$
introduced in Section~3.1, expressed in percentage points
(pp) relative to the onboard-only baseline.

\begin{figure}[!h]
\centering
\begin{minipage}[t]{0.49\columnwidth}
    \centering
    \includegraphics[width=\linewidth]{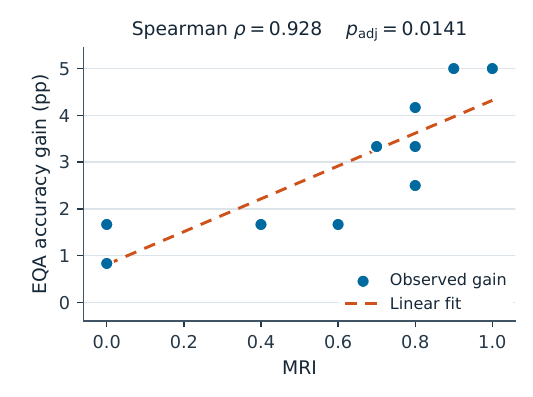}
    \vspace{-1mm}
    \small (a) Town04
\end{minipage}
\hfill
\begin{minipage}[t]{0.49\columnwidth}
    \centering
    \includegraphics[width=\linewidth]{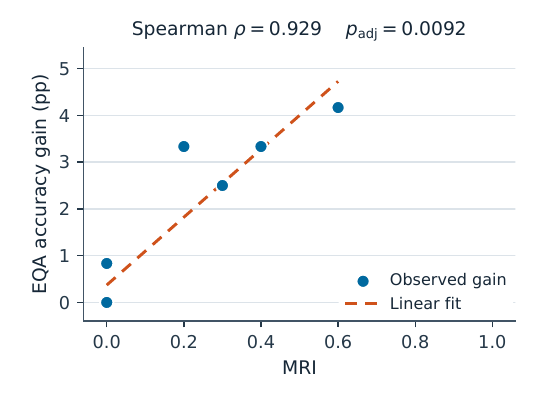}
    \vspace{-1mm}
    \small (b) Town06
\end{minipage}
\vspace{-0.05in}
\caption{Relationship between MRI and EQA accuracy gain.}
\label{fig:mri_eqa_gain}
\end{figure}

We conduct experiments using $N=10$ memory chunks in Town04 and Town06 maps.
Fig.~\ref{fig:mri_eqa_gain} shows a strong positive
relationship between MRI and EQA accuracy gain in both
environments. In Town04, chunks with zero MRI yield
gains below $2$\,pp, whereas those with MRI values of
$0.9$ and $1.0$ achieve gains of $5.0$\,pp. A similar
trend is observed in Town06, where chunks with zero
MRI yield no accuracy improvement, while those with
higher MRI generally contribute larger EQA gains.

We quantify this relationship using Spearman's rank
correlation coefficient. A common probe configuration
is selected across both environments, and two-sided
permutation $p$-values are adjusted for the configuration
search using the maximum absolute correlation across
candidate configurations in each permutation.
Spearman's $\rho$ reaches $0.928$ in Town04
($p_{\rm adj}=0.0141$) and $0.929$ in Town06
($p_{\rm adj}=0.0092$). These strong positive correlations
demonstrate the ability of MRI to identify memory chunks
with greater refinement utility, providing empirical
support for its use as a task-aware proxy for
$\Delta\Psi_n$ and the surrogate objective in
$\mathcal{P}_1$.

\subsection{Optimality Gap and Efficiency of GRPO}
\label{app:complexity}

We benchmark the proposed GRPO against exhaustive search
to assess its optimality gap and computational efficiency.
Exhaustive search enumerates all $2^N$ candidate subsets
$\mathcal{S}\subseteq\mathcal{N}$ to obtain the globally
optimal objective value of $\mathcal{P}_1$:
$V^\star=\max_{\mathcal{S}:\,E^\star(\mathcal{S})
\leq E_{\rm ref}}\sum_{n\in\mathcal{S}}{\rm MRI}_n$.
The relative optimality gap is defined as
$100(V^\star-V_{\rm GRPO})/V^\star$ for $V^\star>0$.

Using the three CARLA environments and refinement budgets
in Section~\ref{sec:experiments}, we evaluate both methods
over 20 paired realizations per town with $N=10$,
using a fixed recording per town and additional
$4$\,dB shadowing. Optimality gaps are averaged across
realizations, and speedup is calculated as the ratio
of mean optimization times.

\begin{table}[!ht]
    \centering
    \caption{Comparison between GRPO and exhaustive search.}
    \label{tab:grpo_exact}
    \vspace{-0.05in}
    \footnotesize
    \renewcommand{\arraystretch}{1.02}
    \setlength{\tabcolsep}{2.5pt}
    \begin{tabular*}{\columnwidth}
    {@{\extracolsep{\fill}}lrrr@{}}
        \toprule
        Metric & Town04 & Town05 & Town06 \\
        \midrule
        Optimal objective $V^\star$
        & 4.2031 & 3.0245 & 3.8615 \\
        GRPO objective $V_{\rm GRPO}$
        & 4.2022 & 3.0245 & 3.8615 \\
        Mean gap (\%) $\downarrow$
        & 0.027 & 0.000 & 0.000 \\
        \bottomrule
    \end{tabular*}
\end{table}

\begin{figure}[!h]
    \centering
    \includegraphics[width=0.88\columnwidth]{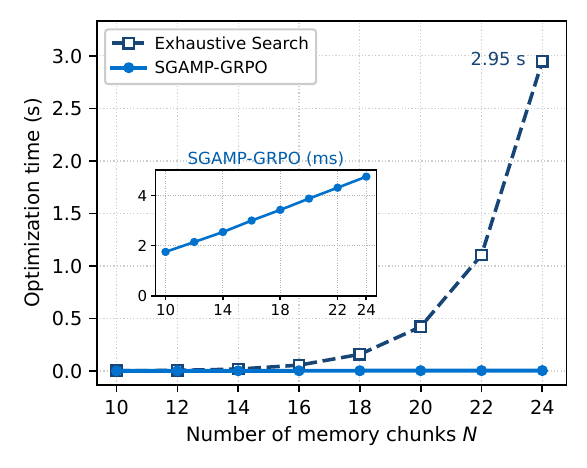}
    \vspace{-0.05in}
    \caption{Optimization time of SGAMP-GRPO and exhaustive search versus the number of memory chunks.}
    \label{fig:grpo_scale}
\end{figure}

Table~\ref{tab:grpo_exact} shows that SGAMP-GRPO attains
the global optimum in 59 of 60 realizations, with a mean
optimality gap of only $0.027\%$ in Town04 and zero in
Town05 and Town06. 
However, GRPO requires at most $\mathcal{O}(N^2)$ candidate feasibility
checks, in contrast to the exponential
computational complexity $\mathcal{O}(2^N)$ in exhaustive search.
To see this computational advantage of GRPO, we further evaluate the computational time by varying $N$ from 10 to 24 while keeping the refinement budgets unchanged. As shown in Fig.~\ref{fig:grpo_scale},
the optimization time of exhaustive search exhibits
exponential-like growth, reaching $2.95$\,s at $N=24$.
In contrast, the optimization time of SGAMP-GRPO
increases only modestly and remains at the millisecond
level. At $N=20$, GRPO achieves a $108.1\times$ speedup
with a mean optimality gap of only $2.57\%$.
These results demonstrate that GRPO can substantially
reduce computational overhead while maintaining
near-optimal solution quality at the evaluated sizes
with measured optimality gaps.

\end{document}